\documentclass[lettersize,journal]{IEEEtran}
\usepackage{amsmath,amsfonts}
\usepackage{algorithmic}
\usepackage{algorithm}
\usepackage{array}
\usepackage[caption=false,font=normalsize,labelfont=sf,textfont=sf]{subfig}
\usepackage{textcomp}
\usepackage{stfloats}
\usepackage{url}
\usepackage{verbatim}
\usepackage{graphicx}
\usepackage{cite}
\usepackage{hyperref}
\hypersetup{
    colorlinks=true,
    citecolor=blue,
    linkcolor=blue,
    urlcolor=blue
}
\usepackage{amssymb}
\usepackage{multirow}
\begin{document}

\title{VTL-GraphNet: A Graph-based Visual–Tactile–Language Fusion Framework with Derived High-level Semantic Priors}

\author{Liang Li,~\IEEEmembership{Graduate Student Member,~IEEE}, Qing-Hao Meng,~\IEEEmembership{Member,~IEEE},
Xu-Yang Dai, and Ming Zeng,~\IEEEmembership{Member,~IEEE}

\thanks{This work was supported by the National Natural Science Foundation of China (Grant Nos 62203321 and 62571368). (Corresponding author: Ming Zeng).}

\thanks{Liang Li, Qing-Hao Meng, and Ming Zeng are with the Institute of Robotics and Autonomous Systems, School of Electrical and Information Engineering, Tianjin University, Tianjin 300072, China (e-mail: liliang\_2026@tju.edu.cn; qh\_meng@tju.edu.cn; zengming@tju.edu.cn).}
\thanks{Xu-Yang Dai is with Great Wall Motor Company Limited, Baoding 071000, China (e-mail: daixuyang@gwm.cn).}
\thanks{\textit{This work is intended for submission to
IEEE Transactions on Cybernetics for possible publication.
Copyright may be transferred without notice, after which
this version may no longer be accessible.}}
}

\maketitle

\begin{abstract}
Visual–tactile perception is essential for intelligent robotic manipulation, providing complementary information about object appearance and physical properties. However, existing methods mainly rely on convolutional or Transformer-based architectures, which provide limited explicit modeling of patch-level relational dependencies and high-level semantic information. To address these limitations, this paper proposes a Visual–Tactile–Language Graph Network (VTL-GraphNet), a graph-based multimodal representation learning framework for object recognition. Specifically, a Patch-to-Graph (P2G) strategy transforms visual and tactile images into modality-specific dynamic graphs to capture neighborhood dependencies and relative feature variations. Furthermore, a derived semantic modality (DSM) is introduced by leveraging a large language model to generate structured semantic descriptions from paired visual–tactile observations without manual text annotations. The perceptual and semantic representations are projected into a common embedding space and integrated through a Learnable Mixture Operator (LMO) with globally learnable modality weights. Extensive experiments on three public datasets (Touch and Go, SSVTP, and VTDaily) and a self-collected dataset (CoRe-VTL) demonstrate the effectiveness of VTL-GraphNet. Ablation studies and feature visualization further illustrate the contributions of graph-based relational modeling and derived semantic enhancement. The proposed framework provides a promising approach to multimodal perception, with potential applications in robotic object understanding, dexterous manipulation, and embodied intelligence.
\end{abstract}


\section{Introduction}

\IEEEPARstart{W}{ith} the rapid development of robotics and embodied intelligence, accurate object recognition and semantic understanding have become fundamental challenges \cite{gupta2021embodied}. Vision provides rich information about object appearance, shape, contours, and surface texture, whereas tactile sensing captures material properties, hardness, roughness, and subtle deformations through direct physical interaction \cite{zheng2025survey}. These two modalities are inherently complementary: vision enables noncontact perception over relatively long distances, while touch provides detailed contact-dependent information that is often difficult to infer from visual observations alone. Consequently, visual--tactile fusion has emerged as an effective approach for improving robots' perception and understanding of their surroundings \cite{lee2019making,lambeta2020digit}. However, most existing studies rely on either unimodal models or visual--tactile bimodal architectures, which remain insufficient for comprehensively characterizing the multilevel physical and semantic attributes of complex objects.

Although visual--tactile fusion has achieved considerable progress, existing methods still face three limitations \cite{navarroguerrero2023visuohaptic}. First, conventional grid- or token-based representations do not necessarily provide explicit graph-based modeling of pairwise patch relationships, limiting the exploitation of modality-specific relational dependencies in visual--tactile representation learning. Second, most methods focus on low-level perceptual feature fusion while neglecting high-level semantic priors, limiting their ability to capture abstract object attributes and improve fine-grained recognition. Third, existing fusion strategies mainly adopt simple concatenation or weighting operations, which provide limited interaction among heterogeneous modalities and hinder the learning of unified semantic representations.

Meanwhile, with the rapid advancement of large language models (LLMs) \cite{brown2020language}, textual information has demonstrated strong generalization capabilities in representing conceptual knowledge, structural attributes, and functional descriptions \cite{zitkovich2023rt2,cheng2026omnivtla}. Such semantic priors can complement visual and tactile observations by describing object attributes that are difficult to infer from sensory data alone. However, their potential for bridging the semantic gap in visual--tactile representation learning remains insufficiently explored.

To address these limitations, this study focuses on three key challenges: constructing structurally consistent representations for visual and tactile data \cite{sanchezgonzalez2020learning}, deriving perception-grounded semantic knowledge from paired visual--tactile observations, and achieving effective integration of heterogeneous perceptual and semantic representations.

\begin{figure*}[!t]
    \centering
    \includegraphics[width=\textwidth]{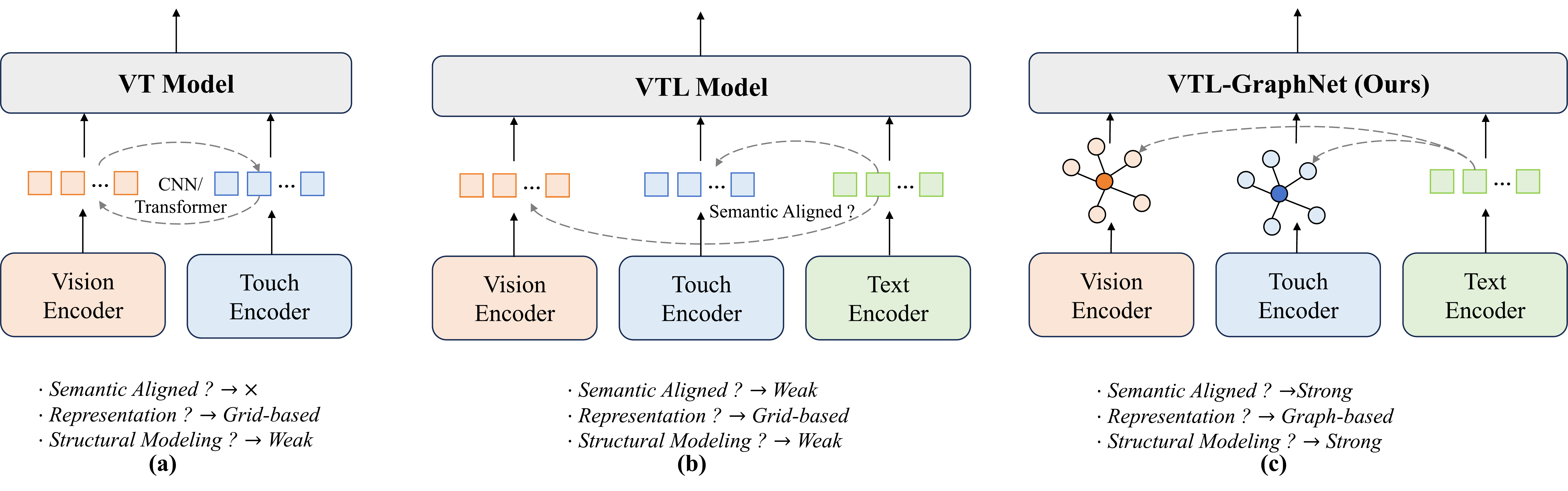}
    \caption{Evolution from conventional visual--tactile
    perception to visual--tactile--language perception
    with semantic enhancement.}
    \label{fig:overview}
\end{figure*}

As illustrated in Fig.~\ref{fig:overview}, multimodal perception is evolving from conventional visual--tactile (VT) paradigms toward visual--tactile--language (VTL) frameworks with semantic priors \cite{ueda2024visuotactile,wang2025damf}. However, existing methods still lack explicit structural modeling and effective semantic guidance, limiting the learning of consistent cross-modal representations. To address these challenges, we propose VTL-GraphNet, a unified VTL fusion framework that integrates modality-specific graph representation learning, a derived semantic modality (DSM), and learnable global modality weighting. By combining modality-specific graph representations with complementary semantic information provided by DSM, VTL-GraphNet enables joint multimodal representation learning.

The main contributions of this work are summarized as follows.

\begin{enumerate}
    \renewcommand{\labelenumi}{\arabic{enumi})}

    \item We propose a unified visual--tactile--language trimodal fusion framework that projects visual appearance information, tactile interaction cues, and textual semantic priors into a shared representation space, thereby enabling complementary perceptual and semantic representation learning.

    \item We develop a graph-based representation learning backbone, termed Patch-to-Graph (P2G), which constructs dynamic graphs from modality-specific patch features and employs relational graph convolution to capture pairwise feature variations and neighborhood dependencies beyond conventional grid-based modeling.

    \item We introduce a derived semantic modality by leveraging a large language model to generate global-level descriptions and attribute-level keywords from paired visual--tactile samples. The generated descriptions are encoded into semantic representations containing high-level knowledge of material properties and functional characteristics, providing complementary priors for trimodal fusion.

    \item We design a Learnable Mixture Operator (LMO) that projects visual, tactile, and semantic features into a common embedding space and employs globally learnable modality weights to capture their relative contributions for joint representation learning.
\end{enumerate}

The remainder of this paper is organized as follows. Section~II reviews the related work. Section~III presents the proposed VTL-GraphNet framework. Section~IV describes the datasets. Section~V presents the experimental settings and results. Finally, Section~VI concludes this paper.

\section{Related Work}

\subsection{Visual--Tactile Perception and Fusion}

Existing visual--tactile fusion methods mainly focus on bimodal feature extraction and cross-modal interaction. Most studies adopt dual-stream architectures, in which CNN- or Transformer-based encoders independently extract visual and tactile representations, followed by feature concatenation, element-wise weighting, or attention-based fusion \cite{lee2020making,li2023vitotransformer}. These methods have been investigated in object recognition, grasp outcome prediction, and material property perception \cite{xie2026visualtactile}. For instance, Han et al. \cite{han2024generalizable} proposed a Transformer-based visual--tactile grasping policy for deformable objects to improve grasping generalization. Li et al. \cite{li2025material} developed a visual--tactile material recognition framework based on channel switching and dual cross-attention to enhance cross-modal feature interaction. Zhang et al. \cite{zhang2022visualtactilegraph} proposed a visual--tactile fused graph learning framework that integrates modality-specific representations through a unified affinity graph for object clustering.

However, most existing approaches are still built upon regular grid-based representations, which lack explicit mechanisms for modeling the local topological dependencies and geometric structures inherent in visual and tactile data. This limitation restricts their ability to learn structurally consistent cross-modal representations. Moreover, these methods primarily focus on integrating low-level perceptual features, with limited exploitation of high-level semantic information, thereby constraining their representation capacity and generalization performance.

\subsection{Graph-based Representation Learning}

In recent years, graph neural networks (GNNs) have attracted increasing attention due to their capability of modeling structural relationships in non-Euclidean data. Unlike CNN- or Transformer-based representations, graph-based methods explicitly encode topological relationships through nodes and edges, enabling effective modeling of local dependencies and geometric structures \cite{jiang2019semisupervised,wu2021comprehensivegnn}. Several studies have incorporated graph structures into feature learning. Wang et al. \cite{wang2019dynamicgraphcnn} proposed EdgeConv to model local geometric variations through feature differences. Liu et al. \cite{liu2024relationship} proposed a relationship-enhanced semantic graph to capture high-order semantic relationships between visual and textual representations for fine-grained image--text matching. Wang et al. \cite{wang2026admdp} further integrated graph-based modeling with visual--tactile information for manipulation policy learning. These studies demonstrate the effectiveness of graph structures in capturing relational and geometric information.

Despite their inherent advantages in modeling local topological relationships and geometric structures, graph-based representations remain underexplored in visual--tactile fusion. Most existing visual--tactile methods still rely on regular grid-based representations and lack explicit mechanisms for preserving local structural consistency across modalities. In particular, their ability to characterize contact-induced geometric variations and fine-grained structural relationships remains limited. Therefore, unified graph-based modeling of visual and tactile data provides a promising means of improving the structural consistency and representational capacity of cross-modal features.

\subsection{Vision--Language and Semantic-enhanced Models}

Recent advances in vision--language models (VLMs) and LLMs have demonstrated the importance of semantic information in multimodal perception. Compared with visual or tactile observations alone, textual knowledge provides high-level information about object categories, material properties, and functional characteristics, facilitating cross-modal representation learning and generalization \cite{huang2023language}. Extensive studies have explored vision--language alignment by learning shared semantic spaces. Radford et al. \cite{radford2021learning} proposed Contrastive Language--Image Pre-training (CLIP) for large-scale image--text contrastive learning, while subsequent methods such as Bootstrapping Language--Image Pre-training (BLIP) and Flamingo further improved vision--language understanding and multimodal reasoning \cite{li2022blip,alayrac2022flamingo}. Jiang et al. \cite{jiang2026vtfusion} introduced VTFusion, which employs task-adaptive feature extraction and multimodal fusion to integrate visual and textual information for few-shot industrial anomaly detection. These studies demonstrate the effectiveness of semantic information for improving cross-modal representation consistency.

However, existing semantic enhancement methods mainly focus on vision--language tasks, while their application to visual--tactile learning remains limited. Most visual--tactile approaches rely on low-level perceptual features and lack explicit high-level semantic modeling, resulting in insufficient semantic alignment across heterogeneous modalities. Moreover, existing methods typically rely on external text corpora or predefined labels, while deriving perception-grounded semantic representations directly from visual--tactile observations remains underexplored. Therefore, introducing derived semantic representations from visual--tactile data provides a promising direction for enhancing cross-modal consistency and discriminative capability.

\section{Method}

\begin{figure*}[!t]
    \centering
    \setlength{\abovecaptionskip}{-3pt}
    \includegraphics[width=\textwidth]{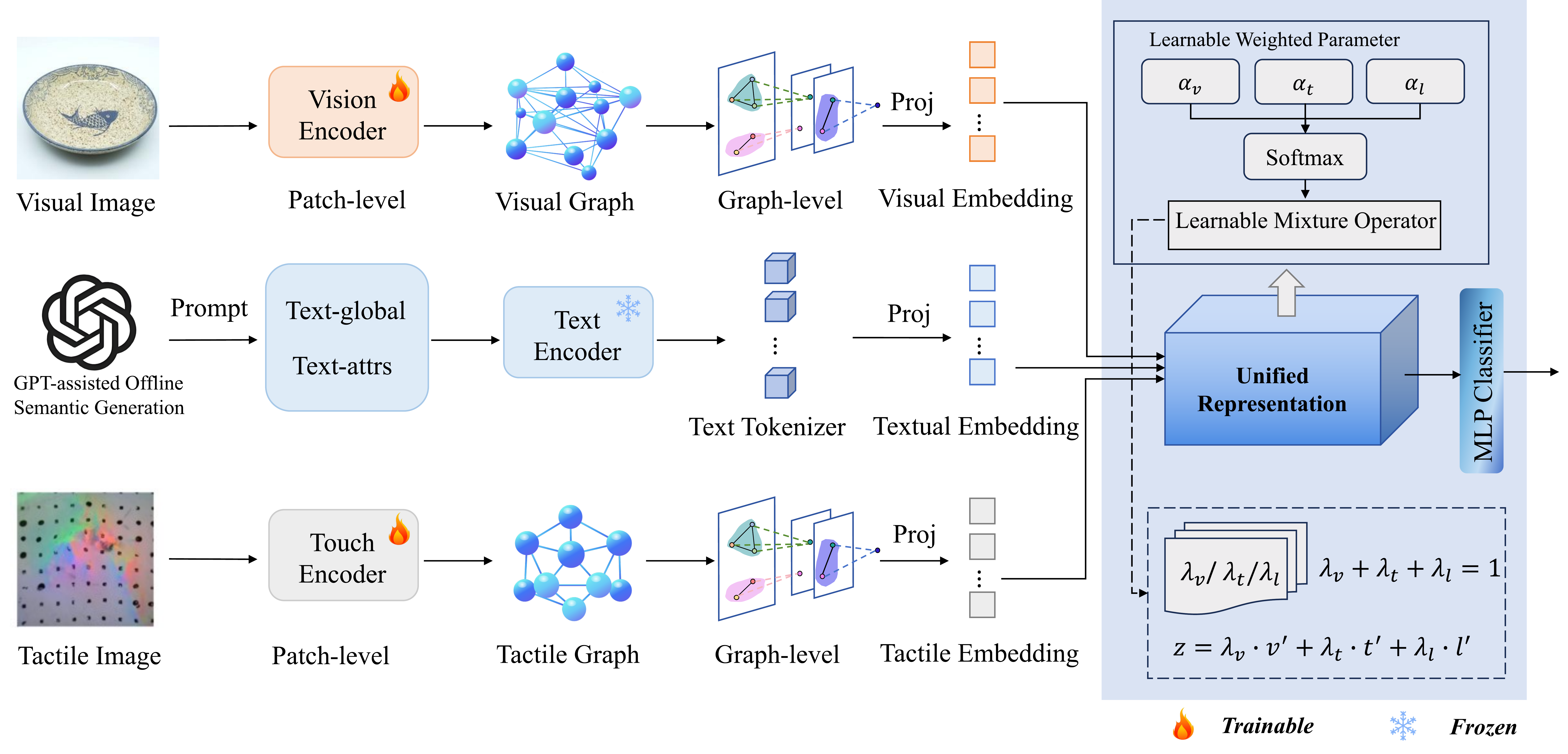}
    \caption{Overall architecture of the proposed VTL-GraphNet framework.}
    \label{fig:framework}
\end{figure*}

This section details the architecture and underlying mechanisms of VTL-GraphNet, which integrates modality-specific graph representations with derived semantic information, as illustrated in Fig.~\ref{fig:framework}. Specifically, visual and tactile features are transformed into dynamic graph representations through the P2G module, while paired visual--tactile observations are converted into semantic embeddings through an LLM-assisted derived semantic modality. The three modality representations are then projected into a common space and fused using jointly optimized learnable modality weights. Finally, the fused representation is fed into a multilayer perceptron (MLP) classifier for object recognition. Overall, VTL-GraphNet integrates modality-specific graph representation learning, derived semantic enhancement, and learnable global modality weighting into a unified framework.

\subsection{Patch-to-Graph (P2G)}

\begin{figure}[!t]
    \centering
    \includegraphics[width=\columnwidth]{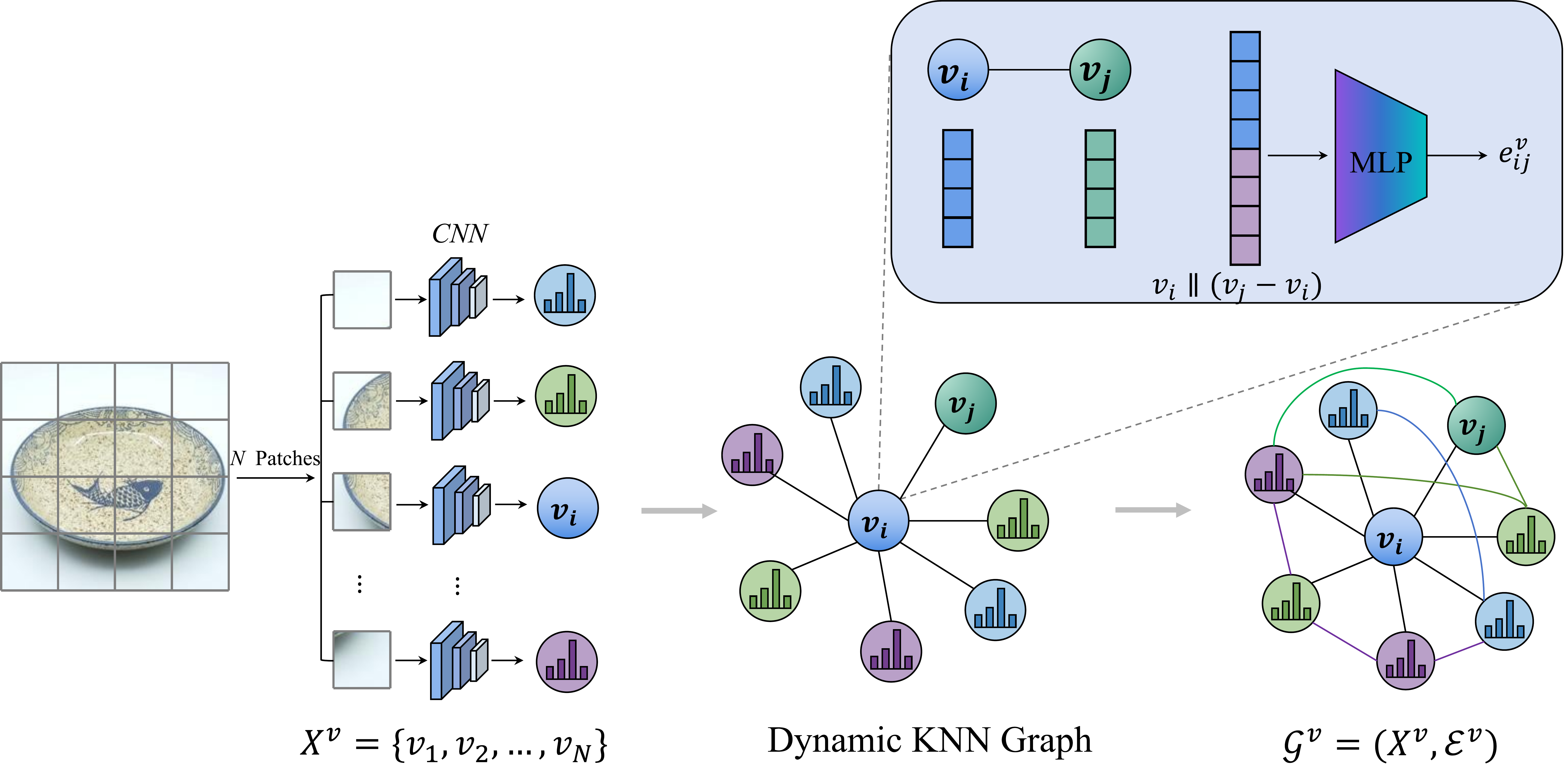}
    \caption{Patch-to-Graph construction and edge feature modeling.}
    \label{fig:p2g}
\end{figure}

Although visual and tactile images are acquired through different sensing mechanisms, both contain local feature dependencies that can be modeled through graph structures. To capture these modality-specific relationships, we transform visual and tactile images into patch-based dynamic graphs with modality-specific node and edge features. As illustrated in Fig.~\ref{fig:p2g}, this process converts regular-grid image representations into graph-structured representations.

For the visual input image $I_v$ and tactile input image $I_t$, we first partition each image into $N$ nonoverlapping patches of equal size. Each patch is then mapped to a corresponding node feature through a modality-specific convolutional embedding layer:
\begin{equation}
\mathbf{v}_i \in \mathbb{R}^{D}, \quad
\mathbf{t}_i \in \mathbb{R}^{D}, \quad
i=1,\ldots,N,
\label{eq:node_features}
\end{equation}
where $\mathbf{v}_i$ and $\mathbf{t}_i$ denote the node embeddings of the $i$th visual and tactile patches, respectively, and $D$ denotes the feature dimension. We then define:
\begin{equation}
\mathbf{V} =
[\mathbf{v}_1,\mathbf{v}_2,\ldots,\mathbf{v}_N],
\quad
\mathbf{T} =
[\mathbf{t}_1,\mathbf{t}_2,\ldots,\mathbf{t}_N].
\label{eq:feature_matrices}
\end{equation}
Accordingly, the visual and tactile images are represented as the following node sets:
\begin{equation}
\mathcal{X}^{v} =
\{\mathbf{v}_i\}_{i=1}^{N},
\quad
\mathcal{X}^{t} =
\{\mathbf{t}_i\}_{i=1}^{N}.
\label{eq:node_sets}
\end{equation}

To capture discriminative relationships among patch-level representations, we construct modality-specific graphs using the K-nearest neighbor (KNN) algorithm in the learned feature space. Unlike fixed spatial neighborhoods, feature-space neighborhoods allow patches with similar representations to establish connections regardless of their spatial locations. Specifically, for each visual node $\mathbf{v}_i$ and tactile node $\mathbf{t}_i$, their respective neighbors are determined as follows:
\begin{equation}
\mathcal{N}^{v}(i) =
\operatorname{KNN}(\mathbf{v}_i),
\quad
\mathcal{N}^{t}(i) =
\operatorname{KNN}(\mathbf{t}_i).
\label{eq:knn}
\end{equation}

It should be noted that feature-space proximity represents similarity between learned patch representations rather than explicit spatial adjacency or physical correspondence. Accordingly, the edge sets of the visual and tactile graphs are defined as follows:
\begin{equation}
\mathcal{E}^{v} =
\{(i,j)\mid j\in\mathcal{N}^{v}(i)\},
\quad
\mathcal{E}^{t} =
\{(i,j)\mid j\in\mathcal{N}^{t}(i)\}.
\label{eq:edge_sets}
\end{equation}

To further characterize local feature relationships between patches, for an edge $(i,j)\in\mathcal{E}^{v}$ in the visual graph, we define edge features for the visual graph as:
\begin{equation}
\mathbf{e}_{ij}^{v} =
\phi\left(
[\mathbf{v}_i \parallel
(\mathbf{v}_j-\mathbf{v}_i)]
\right),
\label{eq:visual_edge}
\end{equation}
where the difference term $(\mathbf{v}_j-\mathbf{v}_i)$ captures local feature variations between neighboring patches, providing additional information for characterizing local feature relationships. The concatenated representation $\mathbf{v}_i \parallel (\mathbf{v}_j-\mathbf{v}_i)$ preserves both the central-node feature and its relative variation, and $\phi(\cdot)$ is implemented using an MLP to learn relational representations.

For an edge $(i,j)\in\mathcal{E}^{t}$ in the tactile graph, the corresponding edge feature is defined as:
\begin{equation}
\mathbf{e}_{ij}^{t} =
\psi\left(
[\mathbf{t}_i \parallel
(\mathbf{t}_j-\mathbf{t}_i)]
\right),
\label{eq:tactile_edge}
\end{equation}
where the difference term $(\mathbf{t}_j-\mathbf{t}_i)$ captures relative feature variations between neighboring tactile patches. These variations provide informative cues for characterizing material properties and surface textures. The concatenated representation preserves both the local tactile feature and its relative variation, and $\psi(\cdot)$ is implemented using an MLP to learn tactile relational representations.

Through patch-based discretization, dynamic KNN graph construction, and modality-specific edge feature modeling for the visual and tactile images, we obtain two dynamic graph representations with a consistent structural form but complementary signal characteristics:
\begin{equation}
\mathcal{G}^{v} =
(\mathcal{X}^{v},\mathcal{E}^{v}),
\quad
\mathcal{G}^{t} =
(\mathcal{X}^{t},\mathcal{E}^{t}).
\label{eq:dynamic_graphs}
\end{equation}

The resulting visual and tactile graphs follow a unified graph-based representation paradigm while preserving modality-specific topological relationships. Although the two graphs share a common construction principle, their node features and neighborhood structures are independently determined. This formulation facilitates subsequent multimodal representation learning without imposing explicit spatial correspondence or structural alignment between the two modalities.

\subsection{Graph-to-Embedding (G2E)}

The G2E module performs graph-structured representation learning for visual and tactile modalities. By aggregating node features and edge relations, it captures local relational patterns while preserving modality-specific characteristics. The resulting node representations are further aggregated to obtain global graph embeddings.

We then employ a relation-aware graph convolution to update the node representations. Specifically, each node is updated through a weighted combination of its own feature, the aggregated features of its neighboring nodes, and the corresponding edge-relation features. For a visual node $\mathbf{v}_i$, the residual feature increment at the $(l+1)$-th layer is computed as:
\begin{equation}
\begin{aligned}
\Delta\mathbf{v}_i^{(l+1)}
={}&\sigma\Bigg(
\mathbf{W}_1^{(l)}\mathbf{v}_i^{(l)}
\\
&+\frac{1}{|\mathcal{N}^{v}(i)|}
\sum_{j\in\mathcal{N}^{v}(i)}
\left(
\mathbf{W}_2^{(l)}\mathbf{v}_j^{(l)}
+\mathbf{W}_3^{(l)}\mathbf{e}_{ij}^{v}
\right)
\Bigg),
\end{aligned}
\label{eq:visual_gcn}
\end{equation}
where $\mathbf{W}_1^{(l)}$, $\mathbf{W}_2^{(l)}$, and $\mathbf{W}_3^{(l)}$ are learnable transformation matrices applied to the central-node feature, neighboring-node features, and edge-relation features, respectively. This operation jointly models local node information, neighborhood context, and pairwise feature relationships. The nonlinear activation function $\sigma(\cdot)$ is implemented using the Gaussian Error Linear Unit (GELU), while the neighborhood set $\mathcal{N}^{v}(i)$ is dynamically recomputed through KNN search based on the node representations at the $l$-th layer.

The residual feature increment for a tactile node $\mathbf{t}_i$ is computed using the same formulation as the visual node, with independent parameters for the tactile branch:

\begin{equation}
\begin{aligned}
\Delta\mathbf{t}_i^{(l+1)}
={}&\sigma\Bigg(
\widetilde{\mathbf{W}}_1^{(l)}\mathbf{t}_i^{(l)}
\\
&+\frac{1}{|\mathcal{N}^{t}(i)|}
\sum_{j\in\mathcal{N}^{t}(i)}
\left(
\widetilde{\mathbf{W}}_2^{(l)}\mathbf{t}_j^{(l)}
+\widetilde{\mathbf{W}}_3^{(l)}\mathbf{e}_{ij}^{t}
\right)
\Bigg),
\end{aligned}
\label{eq:tactile_gcn}
\end{equation}
where $\widetilde{\mathbf{W}}_1$, $\widetilde{\mathbf{W}}_2$, and $\widetilde{\mathbf{W}}_3$ are modality-specific learnable parameters of the tactile branch. The neighborhood set $\mathcal{N}^{t}(i)$ is dynamically constructed from the tactile node representations at the $l$-th layer. Although the two branches adopt the same graph convolution formulation, their parameters are optimized independently to preserve the modality-specific characteristics of visual appearance and tactile interaction.

Visual textures and tactile deformations exhibit hierarchical spatial patterns. Therefore, we stack $L$ relation-aware graph convolution layers to progressively enlarge the receptive field and capture both local details and long-range structural dependencies. To alleviate over-smoothing and optimization degradation in deep graph networks, residual connections are introduced at each layer:

\begin{equation}
\mathbf{v}_i^{(l+1)}
=\mathbf{v}_i^{(l)}+\Delta\mathbf{v}_i^{(l+1)},\quad
\mathbf{t}_i^{(l+1)}
=\mathbf{t}_i^{(l)}+\Delta\mathbf{t}_i^{(l+1)},
\label{eq:residual_update}
\end{equation}
where $\Delta\mathbf{v}_i^{(l+1)}$ and $\Delta\mathbf{t}_i^{(l+1)}$ denote the outputs of the visual and tactile graph convolution operations defined above, respectively. Batch normalization is subsequently applied to the updated node representations. The residual connections and normalization operation jointly stabilize information propagation and facilitate the optimization of the stacked graph convolution layers.

After $L$ layers of message passing, we obtain the final visual and tactile node representations, denoted by $\{\mathbf{v}_i^{(L)}\}_{i=1}^{N_v}$ and $\{\mathbf{t}_i^{(L)}\}_{i=1}^{N_t}$, respectively. At this stage, the visual node features encode multiscale information ranging from fine-grained local textures to global structural patterns, whereas the tactile node features capture information ranging from local contact responses to regional deformation patterns.

To obtain graph-level representations for the two modalities, we apply global attention pooling to each graph, allowing the model to assign larger weights to more discriminative nodes:
\begin{equation}
\widetilde{\mathbf{v}}
=
\operatorname{Pool}_{\mathrm{att}}
\left(\{\mathbf{v}_i^{(L)}\}\right),
\quad
\widetilde{\mathbf{t}}
=
\operatorname{Pool}_{\mathrm{att}}
\left(\{\mathbf{t}_i^{(L)}\}\right),
\label{eq:attention_pooling}
\end{equation}
where this operation produces a global visual embedding $\widetilde{\mathbf{v}}\in\mathbb{R}^{d}$ and a global tactile embedding $\widetilde{\mathbf{t}}\in\mathbb{R}^{d}$.

\subsection{Text-to-Embedding (T2E)}
\label{subsec:t2e}

Although visual and tactile modalities provide rich perceptual information, they remain limited in capturing high-level semantic knowledge, such as category concepts, material attributes, and functional properties. To address this limitation, we introduce a GPT-5-assisted DSM that generates perception-grounded semantic representations from paired visual--tactile observations. Given a visual observation $\mathbf{V}$ and its corresponding tactile observation $\mathbf{T}$, the DSM is formulated as:
\begin{equation}
\mathbf{S}=F(\mathbf{V},\mathbf{T}),
\label{eq:dsm}
\end{equation}
where $F(\cdot)$ denotes the semantic generation function that transforms low-level perceptual observations into a high-level semantic representation. The DSM is derived from visual--tactile observations and the pretrained knowledge of the LLM, rather than independently acquired sensory information. It aims to enrich perceptual representations through high-level semantic abstraction.

\begin{figure}[!t]
    \centering
    \includegraphics[width=\columnwidth]{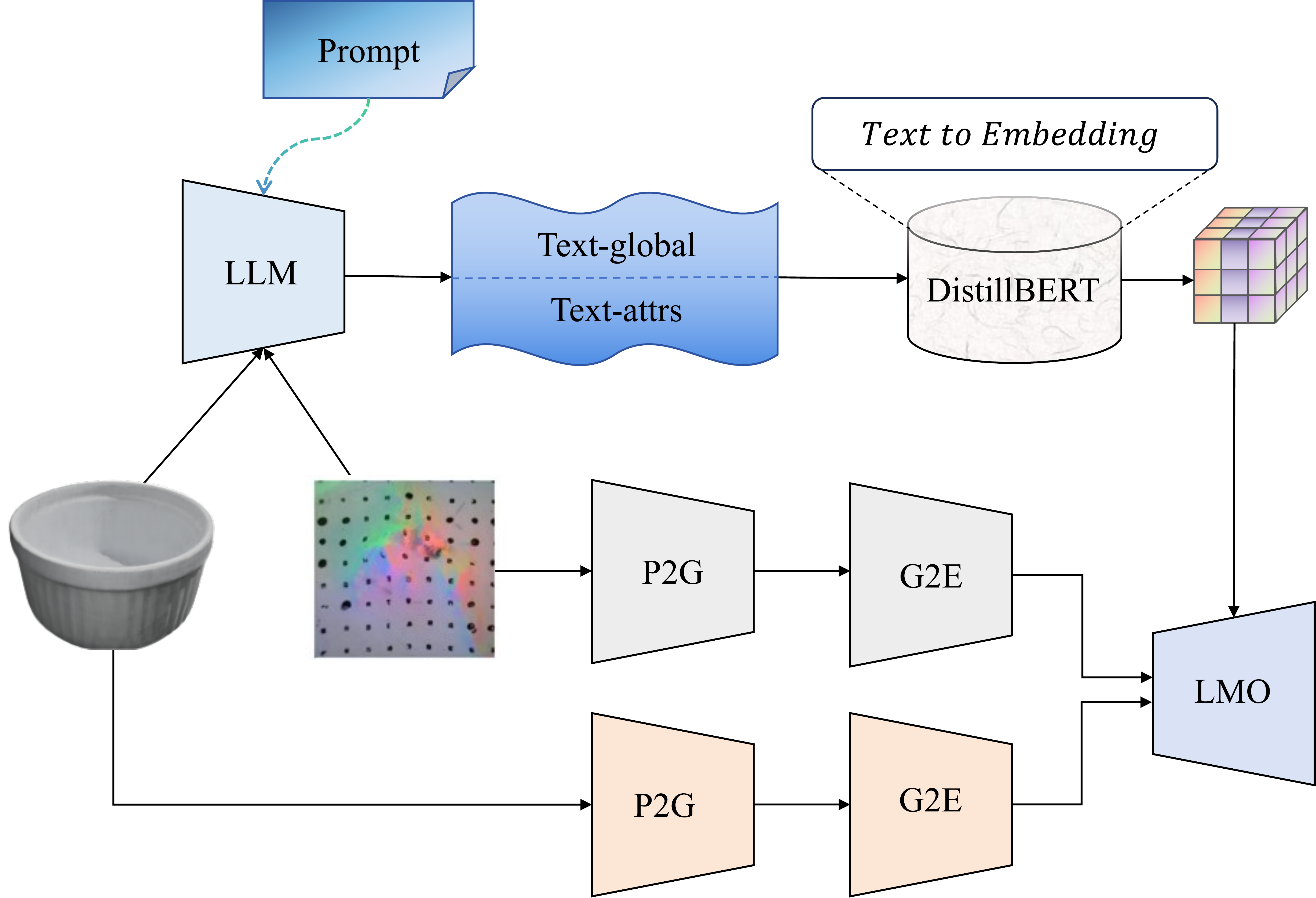}
    \caption{Pipeline of GPT-5-assisted DSM construction and VTL fusion.}
    \label{fig:dsm}
\end{figure}

As illustrated in Fig.~\ref{fig:dsm}, the DSM construction process uses a designed prompt to guide GPT-5 in generating structured semantic descriptions. These descriptions are subsequently encoded by DistilBERT into semantic embeddings, which are then integrated with the visual and tactile graph representations through the LMO for trimodal object recognition.

In this work, the semantic generation function $F(\mathbf{V},\mathbf{T})$ is instantiated using GPT-5 conditioned on paired visual--tactile observations. The overall process comprises three stages: prompt construction, semantic generation, and semantic embedding.

\subsubsection{Prompt Construction}

Given a visual input $I_v$ and its corresponding tactile input $I_t$, we construct a structured prompt as:
\begin{equation}
\begin{aligned}
P &= P(I_v,I_t)\\
  &= T\left(f_v(I_v),f_t(I_t)\right),
\end{aligned}
\label{eq:prompt}
\end{equation}
where $f_v(\cdot)$ and $f_t(\cdot)$ denote the functions used to extract descriptive cues from the visual and tactile observations, respectively, and $T(\cdot)$ denotes a predefined prompt template. These cues are automatically derived from the input observations during the offline semantic-generation stage, without using ground-truth class labels or manually annotated semantic descriptions. They are subsequently inserted into the predefined prompt template $T(\cdot)$ to guide GPT-5 in generating structured semantic descriptions. Specifically, the prompt template is formulated as:

\begin{quote}
``The object appears $\langle f_v(I_v)\rangle$ and feels $\langle f_t(I_t)\rangle$. Describe its observable geometric structure, surface appearance, material-related properties, and contact-induced physical characteristics. Based on the available visual and tactile evidence, provide plausible interpretations of the object's category-related characteristics and potential functional properties when sufficiently supported by the observations. Clearly distinguish directly observable attributes from inferred semantic information. Do not use ground-truth class labels, dataset annotations, or external object identity information.''
\end{quote}

GPT-5 generates two complementary levels of semantic descriptions. The global-level description captures overall geometric structures, appearance, spatial characteristics, and potentially inferred category-related and functional information. The attribute-level description focuses on material properties, surface textures, tactile characteristics, and contact-induced deformations. Neither description uses ground-truth class labels or dataset annotations.

To investigate the influence of category-related and functional cues, two additional DSM variants are constructed through post-generation filtering. Category-Removed DSM excludes explicit object names, category labels, and directly identifying expressions while retaining perceptual attributes and potentially functional information. Attribute-Only DSM further removes functional cues, retaining only geometric, material, surface, and tactile attributes. The semantic generation process is formulated as:
\begin{equation}
\mathrm{Text}=\operatorname{LLM}(I_v,I_t).
\label{eq:semantic_generation}
\end{equation}

\subsubsection{Text Embedding}

To obtain semantic representations, we employ DistilBERT as the text encoder and freeze its parameters during training. The encoded semantic embeddings serve as fixed semantic priors for cross-modal alignment, providing high-level guidance for visual and tactile representation learning.

Given a text sequence $\{w_1,\ldots,w_T\}$, the token-level representations produced by DistilBERT are:
\begin{equation}
h_1,\ldots,h_T
=
\operatorname{DistilBERT}(w_1,\ldots,w_T).
\label{eq:distilbert}
\end{equation}

We use the representation corresponding to the [CLS] token as the sentence-level semantic embedding:
\begin{equation}
\mathbf{x}=h_{\mathrm{[CLS]}}
\in\mathbb{R}^{d_x}.
\label{eq:cls}
\end{equation}

The [CLS] representation provides sentence-level aggregation and captures high-level semantics from the combined global-level and attribute-level descriptions, including potentially inferred category-related and functional information, geometric concepts such as hexagonal and cylindrical, material properties such as metal and rubber, and tactile attributes such as rigid, smooth, and grainy. Compared with the patch-level relational features of the visual and tactile graphs, this semantic embedding provides a higher level of semantic abstraction, complementing direct perceptual representations in multimodal feature learning.

\subsubsection{Feature Projection}

To map the semantic embedding into the same representation space as the visual and tactile modalities, we apply a learnable affine transformation:
\begin{equation}
\mathbf{x}'=\mathbf{W}\mathbf{x}+\mathbf{b},
\label{eq:semantic_projection}
\end{equation}
where $\mathbf{x}'\in\mathbb{R}^{d}$ denotes the projected semantic representation. The resulting vector serves as the final textual embedding for multimodal fusion. Its semantic stability and cross-sample consistency enhance category discrimination and high-level semantic alignment across the visual and tactile representations. For an unseen sample during inference, the corresponding DSM is generated from its paired visual--tactile observations using the same GPT-5-assisted procedure and prompt template as those used for the training samples. This semantic generation is performed as an offline preprocessing step before VTL-GraphNet inference and does not require access to the ground-truth class label. The generated description is subsequently encoded by the frozen DistilBERT encoder and projected into the shared embedding space for fusion with the visual and tactile representations.

\subsection{Learnable Tri-modal Fusion}

To integrate the three modality embeddings, we design an LMO based on globally learnable modality weights. The operator adjusts the relative contributions of the visual, tactile, and semantic modalities during training to obtain a unified cross-modal representation. For the projected modality embeddings, three learnable scalar parameters are introduced:
\begin{equation}
\alpha_v,\alpha_t,\alpha_x\in\mathbb{R}^{+}.
\label{eq:modality_parameters}
\end{equation}

These parameters are normalized by a Softmax function to obtain the modality mixture coefficients:
\begin{equation}
\lambda_i=
\frac{\exp(\alpha_i)}
{\exp(\alpha_v)+\exp(\alpha_t)+\exp(\alpha_x)},
\quad
i\in\{v,t,x\}.
\label{eq:softmax_weights}
\end{equation}

This normalization ensures that the three coefficients sum to one, providing a clear probabilistic interpretation and improving optimization stability. The LMO then combines the three modality embeddings according to the normalized weights:
\begin{equation}
\mathbf{z}
=
\lambda_v\mathbf{v}'
+
\lambda_t\mathbf{t}'
+
\lambda_x\mathbf{x}',
\label{eq:fusion}
\end{equation}
where $\lambda_v$, $\lambda_t$, and $\lambda_x$ denote the normalized modality weights. It should be noted that $\alpha_v$, $\alpha_t$, and $\alpha_x$ are global trainable scalar parameters shared across all samples rather than sample-dependent coefficients. These parameters are jointly optimized with the network during training, allowing the model to learn the relative contribution of each modality from the training data.

The fused representation $\mathbf{z}$ is subsequently fed into an MLP classifier to obtain the unnormalized class prediction scores:
\begin{equation}
\mathbf{o}
=
\operatorname{MLP}_{\mathrm{cls}}(\mathbf{z}).
\label{eq:classification}
\end{equation}

During training, the logits $\mathbf{o}$ are optimized against the ground-truth label $y$ using the cross-entropy loss. During inference, the predicted class is determined as:
\begin{equation}
\hat{y}
=
\arg\max_c o_c.
\label{eq:prediction}
\end{equation}

\section{Dataset Settings}
\label{sec:datasets}

This section introduces the datasets used to evaluate VTL-GraphNet, including a self-collected visual--tactile--language dataset (CoRe-VTL) and several public visual--tactile datasets. CoRe-VTL was used to evaluate the method under real-world acquisition conditions, while the public datasets were used to assess its performance across diverse data distributions.

\subsection{CoRe-VTL Dataset}
\label{subsec:core-vtl}

CoRe-VTL comprises paired visual observations, tactile data, and derived semantic descriptions. RGB images were captured using a camera, while tactile images were acquired using a GelSight Mini sensor following protocols similar to the TacQuad dataset \cite{feng2025anytouch} and Touch and Go \cite{yang2022touchandgo}. Synchronized visual--tactile observations were collected through interactions at multiple contact locations, covering diverse surface and material characteristics.

\begin{figure}[!t]
    \centering
    \includegraphics[width=\columnwidth]{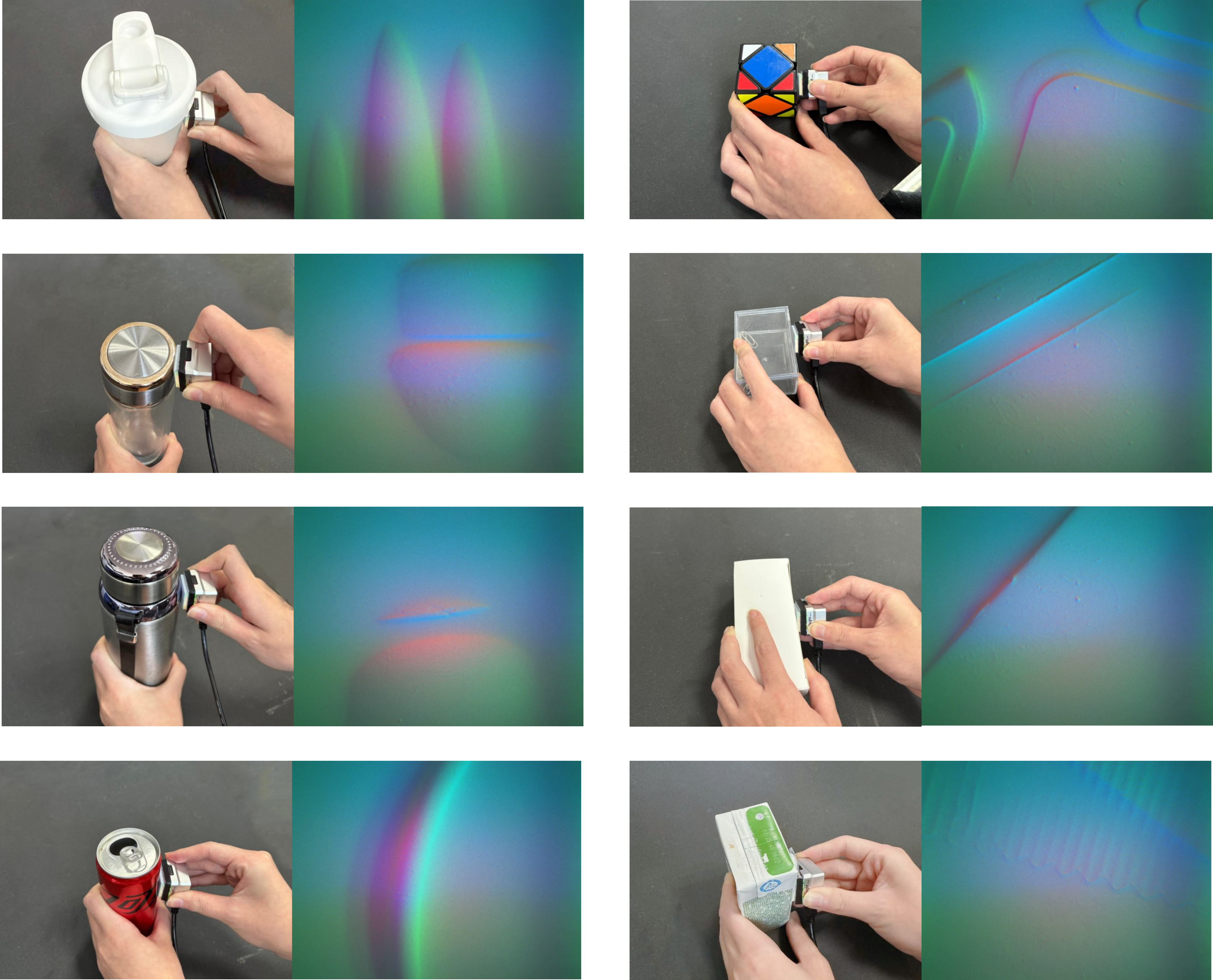}
    \caption{Representative samples from the CoRe-VTL dataset.}
    \label{fig:core_vtl_samples}
\end{figure}

The dataset contains eight categories of everyday objects, including metal containers, plastic boxes, paper packages, and beverage cans. As illustrated in Fig.~\ref{fig:core_vtl_samples}, each sample consists of a paired visual image and tactile image, with the latter capturing local contact-induced deformation and texture information. For instance-level evaluation, each physical object was assigned a unique identifier shared across all its observations. All observations from the same object were treated as a single group to ensure that training and test sets contained disjoint physical instances.

For each visual--tactile pair, GPT-5 was employed offline to generate global-level and attribute-level semantic descriptions, covering geometric, material, and tactile properties, as well as potentially inferred category-related and functional information. No ground-truth labels or dataset annotations were provided during generation. Category-Removed DSM and Attribute-Only DSM were further obtained through post-generation filtering, as described in Section~\ref{subsec:t2e}, and evaluated in Section~\ref{subsec:ablation}. The generated descriptions were fixed during training. All images underwent consistent resizing and numerical normalization before patch-based graph construction.

\subsection{Public Datasets}
\label{subsec:public-datasets}

Three public visual--tactile datasets, including Touch and Go \cite{yang2022touchandgo}, SSVTP \cite{kerr2023ssvtp}, and VTDaily \cite{li2026vtgcn}, were used to evaluate the proposed method across different acquisition protocols, object categories, and task settings. Their sources, acquisition methods, and tactile sensor configurations are summarized in Table~\ref{tab:dataset_comparison}. Touch and Go focuses on real-world visual--tactile perception, SSVTP emphasizes material and local structural information, while VTDaily covers diverse everyday objects and scenes.

\begin{table}[!t]
    \centering
    \caption{Characteristics of the Datasets Used in This Study}
    \label{tab:dataset_comparison}
    \begin{tabular}{lccc}
        \hline
        \textbf{Dataset} &
        \textbf{Data Source} &
        \textbf{Real-world} &
        \textbf{Tactile Sensor} \\
        \hline
        Touch and Go & Human & \checkmark & GelSight \\
        SSVTP & Robotic & \checkmark & DIGIT \\
        VTDaily & Robotic & \checkmark & PX-6AX Gen2 \\
        CoRe-VTL & Human & \checkmark & GelSight Mini \\
        \hline
    \end{tabular}
\end{table}

\begin{figure*}[!t]
    \centering
    \includegraphics[width=0.8\textwidth]{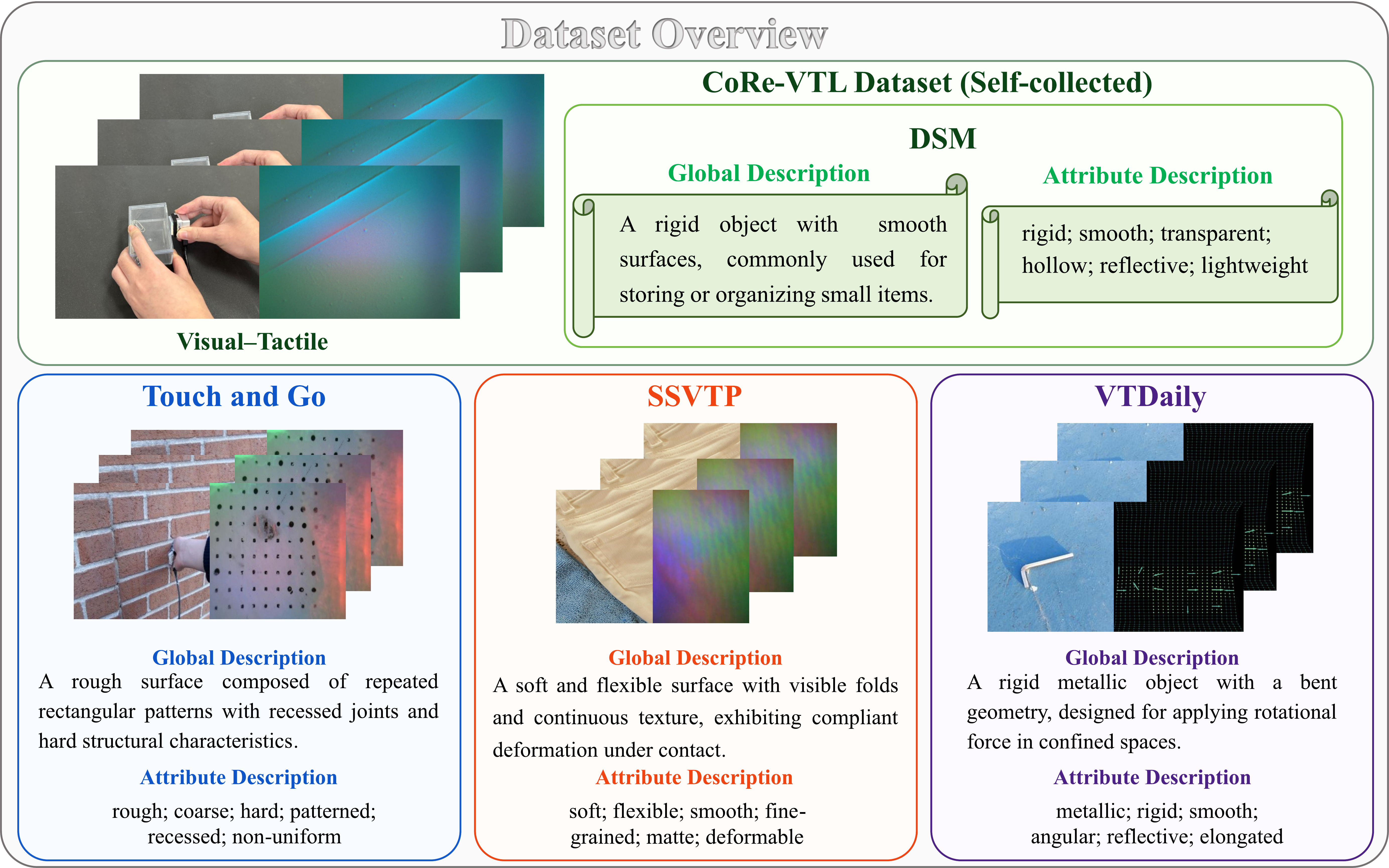}
    \caption{Representative visual--tactile samples and generated DSM examples from different datasets.}
    \label{fig:public_samples}
\end{figure*}

The same preprocessing pipeline was applied to all public
datasets, including image resizing, numerical normalization,
and patch partitioning. Semantic descriptions were generated
from paired visual--tactile observations using the procedure
described in Section~\ref{subsec:t2e}, without access to
ground-truth labels or dataset annotations. Representative
samples and their generated DSM descriptions are presented
in Fig.~\ref{fig:public_samples}.

\section{Experiments}
\label{sec:experiments}

\subsection{Experimental Setup}
\label{subsec:experimental_setup}

All experiments were conducted using PyTorch 2.0.0 and CUDA 12.8 on Ubuntu 20.04, with an NVIDIA RTX 4090 GPU (24 GB memory) and an Intel Xeon Platinum 8352V CPU (16 vCPUs, 2.10 GHz). The model was trained for 100 epochs using AdamW, with an initial learning rate of $1\times10^{-4}$, weight decay of $1\times10^{-5}$, and a batch size of 16. Cross-entropy loss was used for supervision. Visual and tactile images were resized to $224\times224$ and normalized. Stratified five-fold cross-validation was adopted at the paired-sample level. Each visual--tactile pair and its corresponding DSM were treated as an indivisible sample, with folds stratified by object category. To evaluate generalization to unseen physical objects, an additional object-instance-disjoint evaluation was conducted by grouping all observations from the same physical object. Mean and standard deviation across the five folds were reported.

Accuracy was used as the primary evaluation metric, with Precision, Recall, and F1-score also reported. All compared methods used consistent data partitions, preprocessing procedures, and evaluation metrics unless otherwise specified. Paired t-tests were conducted on fold-level classification accuracies to assess statistical significance. The key hyperparameter settings are summarized in Table~\ref{tab:hyperparameters}.

\begin{table}[!t]
    \centering
    \caption{Key Hyperparameters of VTL-GraphNet}
    \label{tab:hyperparameters}
    \small
    \setlength{\tabcolsep}{5pt}
    \renewcommand{\arraystretch}{1.15}
    \begin{tabular}{lc}
        \hline
        \textbf{Hyperparameter} & \textbf{Value} \\
        \hline
        P2G feature dimension & 192 \\
        Number of P2G blocks & 12 \\
        Initial KNN neighbors & 9 \\
        KNN range in P2G & 9$\rightarrow$18 \\
        Dilation schedule & 1$\rightarrow$3 \\
        Graph convolution type & Relation-aware Graph Conv \\
        Activation function & GELU \\
        Normalization & BatchNorm \\
        Drop path rate & 0.1 \\
        Dropout rate in MLP classifier & 0.2 \\
        \hline
    \end{tabular}
\end{table}

\subsection{Comparison With State-of-the-Art Methods}
\label{subsec:comparison}

To evaluate the effectiveness of VTL-GraphNet, we compared it with representative CNN-, Transformer-, and GNN-based methods under visual (V), tactile (T), and trimodal (VTL) settings, where the semantic modality (L) was instantiated using DSM. These methods cover different feature extraction and fusion strategies, including convolutional encoding, attention-based interaction, and graph-based relational modeling.

Table~\ref{tab:multimodal_performance} summarizes the performance across four datasets. VTL-GraphNet achieves accuracies of 99.38\%, 98.92\%, 98.18\%, and 97.67\% on Touch and Go, SSVTP, VTDaily, and CoRe-VTL, respectively, demonstrating consistently strong performance across diverse datasets. Since consistent comparison results are not available for all baselines across the public datasets, a more detailed comparison was conducted on CoRe-VTL. The compared methods and their modality configurations are listed in Table~\ref{tab:sota_comparison}. As shown in Table~\ref{tab:sota_comparison}, VTL-GraphNet achieves the highest accuracy of 97.67\%, demonstrating competitive performance against representative CNN-, Transformer-, and GNN-based approaches.

\begin{table}[!t]
    \centering
    \caption{Performance on Multimodal Datasets (Mean $\pm$ Std)}
    \label{tab:multimodal_performance}
    \small
    \setlength{\tabcolsep}{3pt}
    \renewcommand{\arraystretch}{1.15}
    \resizebox{\columnwidth}{!}{
    \begin{tabular}{lcccc}
        \hline
        \textbf{Dataset} &
        \textbf{Accuracy} &
        \textbf{Precision} &
        \textbf{Recall} &
        \textbf{F1-score} \\
        \hline
        Touch and Go
        & $99.38\pm0.21$
        & $99.39\pm0.19$
        & $99.33\pm0.25$
        & $99.35\pm0.22$ \\

        SSVTP
        & $98.92\pm0.26$
        & $98.95\pm0.24$
        & $98.88\pm0.29$
        & $98.91\pm0.27$ \\

        VTDaily
        & $98.18\pm0.34$
        & $98.22\pm0.31$
        & $98.11\pm0.37$
        & $98.16\pm0.33$ \\

        CoRe-VTL
        & $97.67\pm0.48$
        & $97.72\pm0.45$
        & $97.58\pm0.52$
        & $97.64\pm0.49$ \\
        \hline
    \end{tabular}
    }
\end{table}

\begin{table}[!t]
    \centering
    \caption{Performance Comparison with State-of-the-Art Methods on CoRe-VTL (Mean $\pm$ Std)}
    \label{tab:sota_comparison}
    \scriptsize
    \setlength{\tabcolsep}{4pt}
    \renewcommand{\arraystretch}{1.2}

    \begin{tabular}{llcc}
        \hline
        \textbf{Backbone} &
        \textbf{Method} &
        \textbf{Modality} &
        \textbf{Accuracy} \\
        \hline

        \multirow{4}{*}{CNN}
        & ResNet~\cite{he2016deep} & V & 92.85 $\pm$ 0.62 \\
        & ConvNeXt-T~\cite{liu2022convnet} & V & 93.76 $\pm$ 0.55 \\
        & Hybrid CNN~\cite{rouhafzay2021transfer} & T & 93.67 $\pm$ 0.58 \\
        & FusionNet~\cite{babadian2023fusion} & V+T & 97.33 $\pm$ 0.39 \\
        \hline

        \multirow{4}{*}{Transformer}
        & ViT~\cite{dosovitskiy2021image} & V & 91.72 $\pm$ 0.83 \\
        & TSMFormer~\cite{wang2025shape} & T & 93.94 $\pm$ 0.51 \\
        & VITO~\cite{li2023vitotransformer} & V+T & 95.58 $\pm$ 0.44 \\
        & DAMF~\cite{wang2025damf} & V+T+L & 97.48 $\pm$ 0.36 \\
        \hline

        \multirow{2}{*}{GNN}
        & MSCNN-GCN~\cite{chen2025mscnngcn} & T & 94.76 $\pm$ 0.49 \\
        & VTGCN~\cite{li2026vtgcn} & V+T & 96.42 $\pm$ 0.41 \\
        \hline

        \textbf{Ours}
        & \textbf{VTL-GraphNet} &
        \textbf{V+T+L} &
        \textbf{97.67 $\pm$ 0.48} \\
        \hline
    \end{tabular}
\end{table}

\begin{figure}[!t]
    \centering
    \includegraphics[width=\columnwidth]{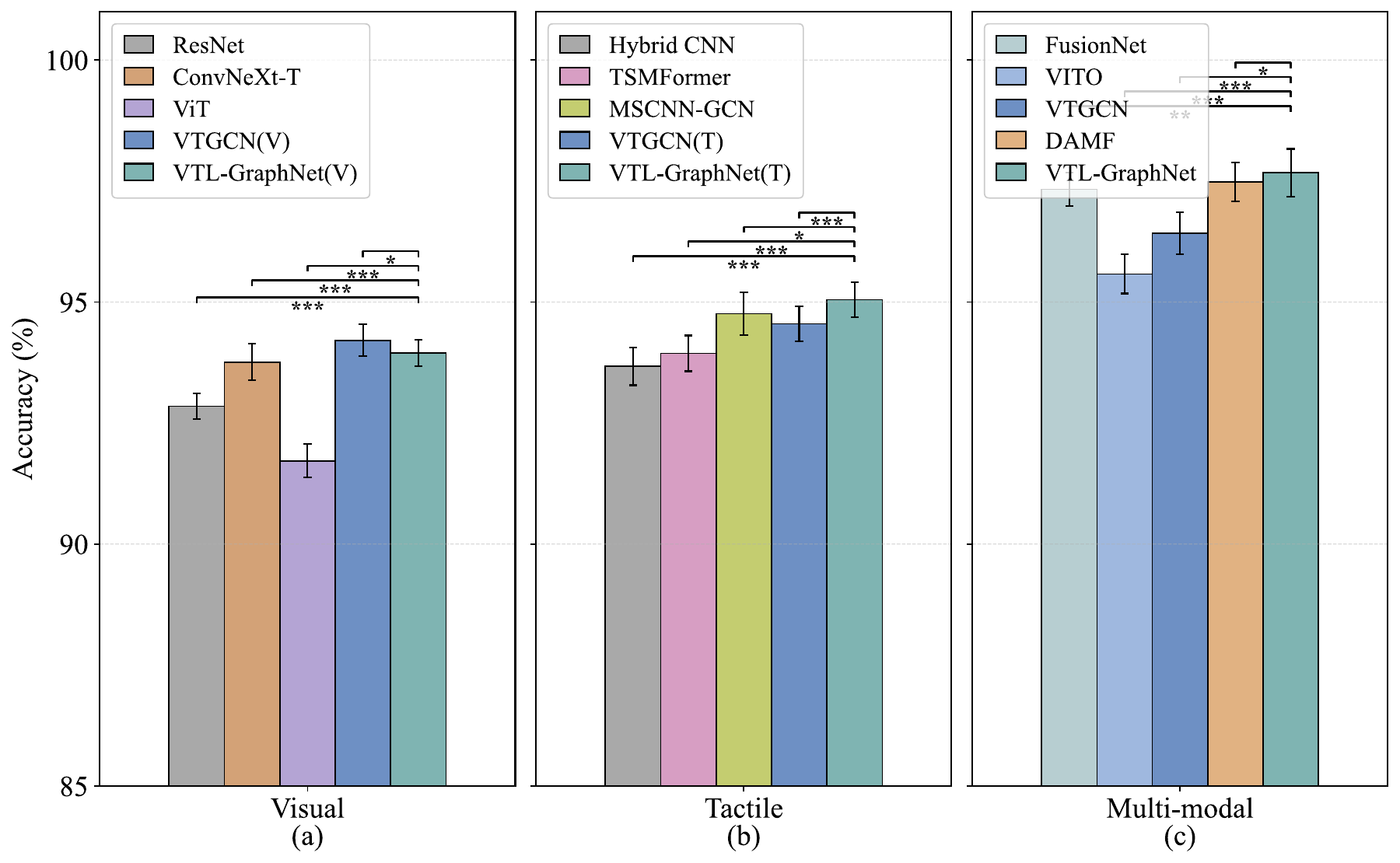}
    \caption{Performance comparison with statistical significance under visual (a), tactile (b), and multimodal (c) settings. *, **, and *** denote statistical significance at $p<0.05$, $p<0.01$, and $p<0.001$, respectively.}
    \label{fig:performance_comparison}
\end{figure}

Fig.~\ref{fig:performance_comparison} further compares the methods under visual-only, tactile-only, and multimodal settings. VTL-GraphNet achieves competitive performance in both unimodal settings, while its trimodal variant obtains the highest accuracy among the compared fusion methods. Although the improvements over strong baselines such as FusionNet and DAMF are relatively modest, the results demonstrate the effectiveness of integrating modality-specific graph representations with complementary semantic information. Paired t-test results in Fig.~\ref{fig:performance_comparison} further indicate statistically significant improvements over most competing methods ($p<0.01$).

\subsection{Ablation and Generalization Studies}
\label{subsec:ablation}

\subsubsection{Modality and Semantic Source Ablation}

To investigate the contributions of different modalities and semantic generation sources, three DSM variants are constructed from visual-only images, tactile-only images, and joint visual--tactile observations. A language-only setting is also introduced to evaluate the discriminative capability of DSM without direct visual and tactile feature inputs. All experiments follow identical data partitions and training configurations. The results are presented in Table~\ref{tab:modality_ablation}.

\begin{table}[!t]
    \centering
    \caption{Ablation Study on Modality Combinations}
    \label{tab:modality_ablation}
    \scriptsize
    \setlength{\tabcolsep}{3pt}
    \renewcommand{\arraystretch}{1.2}

    \begin{tabular}{lccccc}
        \hline
        \textbf{Model} &
        \textbf{V} &
        \textbf{T} &
        \textbf{L} &
        \textbf{DSM Source} &
        \textbf{Accuracy} \\
        \hline

        V-GraphNet
        & $\checkmark$ & & & --
        & $93.95 \pm 0.55$ \\

        T-GraphNet
        & & $\checkmark$ & & --
        & $95.05 \pm 0.46$ \\

        DSM-only
        & & & $\checkmark$ & $S_{vt}$
        & $85.42 \pm 0.72$ \\
        \hline

        VL-GraphNet
        & $\checkmark$ & & $\checkmark$ & $S_v$
        & $94.68 \pm 0.51$ \\

        VL-GraphNet
        & $\checkmark$ & & $\checkmark$ & $S_{vt}$
        & $95.32 \pm 0.43$ \\

        TL-GraphNet
        & & $\checkmark$ & $\checkmark$ & $S_t$
        & $95.46 \pm 0.44$ \\

        TL-GraphNet
        & & $\checkmark$ & $\checkmark$ & $S_{vt}$
        & $95.78 \pm 0.39$ \\

        VT-GraphNet
        & $\checkmark$ & $\checkmark$ & & --
        & $96.60 \pm 0.30$ \\
        \hline

        VTL-GraphNet
        & $\checkmark$ & $\checkmark$ & $\checkmark$ & $S_v$
        & $97.02 \pm 0.38$ \\

        VTL-GraphNet
        & $\checkmark$ & $\checkmark$ & $\checkmark$ & $S_t$
        & $96.91 \pm 0.42$ \\

        \textbf{VTL-GraphNet}
        & $\checkmark$ & $\checkmark$ & $\checkmark$ & $S_{vt}$
        & $\mathbf{97.67 \pm 0.48}$ \\
        \hline
    \end{tabular}

    \vspace{1mm}
    \begin{minipage}{\columnwidth}
        \scriptsize
        \textit{Note:} V, T, and L denote the visual, tactile,
        and language branches, respectively. $S_v$, $S_t$,
        and $S_{vt}$ denote semantic descriptions derived
        from visual-only, tactile-only, and joint
        visual--tactile observations, respectively.
    \end{minipage}
\end{table}

As shown in Table~\ref{tab:modality_ablation}, the language-only setting achieves an accuracy of 85.42\%, indicating that DSM contains discriminative semantic information. Compared with the unimodal baselines, VL with visual-derived DSM and TL with tactile-derived DSM improve classification accuracy by 0.73 and 0.41 percentage points, respectively, suggesting that modality-specific semantic representations can enhance their corresponding perceptual features. Furthermore, the performance differences between modality-specific and jointly generated DSM reveal the indirect contribution of the excluded perceptual modality. Under the trimodal setting, VTL-GraphNet with jointly generated DSM achieves the highest accuracy of 97.67\%, demonstrating the potential benefits of joint visual--tactile semantic generation.

\subsubsection{Component and Architectural Ablation}
\label{subsubsec:component_ablation}

To evaluate the contributions of key components and architectural designs, ablation experiments were conducted on CoRe-VTL, covering component removal, graph construction strategies, and multimodal fusion strategies. Specifically, graph-based representation learning, the feature-difference term, and DSM were individually evaluated. Random, spatial KNN, and feature-space KNN graphs were compared, where spatial KNN uses patch-center distances and feature-space KNN relies on learned patch representations. In addition, concatenation, equal-weight fusion, sample-adaptive gated fusion, and the proposed LMO were compared. All variants maintained consistent data partitions and training configurations.

\begin{table*}[!t]
    \centering
    \caption{Ablation Study of Key Components, Graph Construction, and Fusion Strategies in VTL-GraphNet (Mean $\pm$ Std)}
    \label{tab:component_ablation}
    \scriptsize
    \setlength{\tabcolsep}{6pt}
    \renewcommand{\arraystretch}{1.2}

    \begin{tabular}{lccccc}
        \hline
        \textbf{Variant} &
        \textbf{Graph Type} &
        \textbf{Difference Term} &
        \textbf{DSM} &
        \textbf{Fusion Strategy} &
        \textbf{Accuracy} \\
        \hline

        CNN-based baseline
        & $\times$ & $\times$ & $\times$ & --
        & $96.13 \pm 0.52$ \\

        ViT-based baseline
        & $\times$ & $\times$ & $\times$ & --
        & $96.28 \pm 0.57$ \\
        \hline

        w/o Graph
        & $\times$ & $\times$ & $\checkmark$ & LMO
        & $95.10 \pm 0.61$ \\

        w/o Difference Term
        & Feature KNN & $\times$ & $\checkmark$ & LMO
        & $94.17 \pm 0.68$ \\

        w/o DSM
        & Feature KNN & $\checkmark$ & $\times$ & LMO
        & $96.60 \pm 0.30$ \\
        \hline

        Random Graph
        & Random & $\checkmark$ & $\checkmark$ & LMO
        & $95.83 \pm 0.64$ \\

        Spatial KNN Graph
        & Spatial KNN & $\checkmark$ & $\checkmark$ & LMO
        & $96.82 \pm 0.42$ \\
        \hline

        Concatenation
        & Feature KNN & $\checkmark$ & $\checkmark$ & Concat
        & $96.85 \pm 0.45$ \\

        Equal-weight Fusion
        & Feature KNN & $\checkmark$ & $\checkmark$ & Equal
        & $96.94 \pm 0.41$ \\

        Sample-adaptive Gated Fusion
        & Feature KNN & $\checkmark$ & $\checkmark$ & Gated
        & $97.42 \pm 0.37$ \\
        \hline

        \textbf{VTL-GraphNet (Full Model)}
        & Feature KNN & $\checkmark$ & $\checkmark$ & LMO
        & $\mathbf{97.67 \pm 0.48}$ \\
        \hline
    \end{tabular}
\end{table*}

As shown in Table~\ref{tab:component_ablation}, removing graph-based learning, the difference term, and DSM reduces accuracy from 97.67\% to 95.10\%, 94.17\%, and 96.60\%, respectively. Among graph construction strategies, feature-space KNN achieves the highest accuracy (97.67\%), outperforming random and spatial KNN by 1.84 and 0.85 percentage points, respectively. Regarding fusion, the proposed LMO achieves 97.67\%, exceeding concatenation (96.85\%), equal-weight fusion (96.94\%), and sample-adaptive gated fusion (97.42\%). These results demonstrate the contributions of graph-based representation learning, relative feature modeling, and semantic enhancement, while supporting the effectiveness of globally learnable modality weighting.

\subsubsection{Semantic Contribution and Robustness Evaluation}
\label{subsubsec:semantic_robustness}

To evaluate the contribution and robustness of DSM, three aspects were investigated: semantic content, prompt sensitivity, and semantic corruption. First, Category-Removed DSM excludes explicit category-related information, while Attribute-Only DSM further removes functional cues, retaining only geometric, material, surface, and tactile attributes. Both language-only and trimodal settings were evaluated under identical experimental configurations.

Second, three prompt formulations (concise, itemized, and structured) were compared to assess the sensitivity of DSM to prompt design. Third, semantic robustness was evaluated by introducing contradictory attribute descriptions into different proportions of test samples, together with a shuffled DSM setting. Model parameters remained unchanged during these evaluations.

\begin{table}[!t]
    \centering
    \caption{Semantic Contribution, Prompt Sensitivity, and Robustness Evaluation on CoRe-VTL (Mean $\pm$ Std)}
    \label{tab:semantic_robustness}
    \scriptsize
    \setlength{\tabcolsep}{3pt}
    \renewcommand{\arraystretch}{1.2}

    \begin{tabular}{llc}
        \hline
        \textbf{Model} &
        \textbf{Semantic Setting} &
        \textbf{Accuracy} \\
        \hline

        \multicolumn{3}{c}{\textbf{(a) Semantic Contribution}} \\
        \hline
        DSM-only & Original DSM & $85.42\pm0.72$ \\
        DSM-only & Category-Removed DSM & $79.36\pm0.91$ \\
        DSM-only & Attribute-Only DSM & $76.85\pm1.04$ \\
        VT-GraphNet & Without DSM & $96.60\pm0.30$ \\
        VTL-GraphNet & Original DSM & $\mathbf{97.67\pm0.48}$ \\
        VTL-GraphNet & Category-Removed DSM & $97.21\pm0.29$ \\
        VTL-GraphNet & Attribute-Only DSM & $97.08\pm0.34$ \\
        \hline

        \multicolumn{3}{c}{\textbf{(b) Prompt Sensitivity}} \\
        \hline
        VTL-GraphNet & Concise Prompt & $97.12\pm0.43$ \\
        VTL-GraphNet & Itemized Prompt & $97.45\pm0.39$ \\
        VTL-GraphNet & Structured Prompt (Ours) & $\mathbf{97.67\pm0.48}$ \\
        \hline

        \multicolumn{3}{c}{\textbf{(c) Semantic Robustness}} \\
        \hline
        VTL-GraphNet & Original DSM & $\mathbf{97.67\pm0.48}$ \\
        VTL-GraphNet & Corrupted DSM (10\%) & $97.38\pm0.49$ \\
        VTL-GraphNet & Corrupted DSM (20\%) & $97.03\pm0.55$ \\
        VTL-GraphNet & Corrupted DSM (30\%) & $96.58\pm0.63$ \\
        VTL-GraphNet & Shuffled DSM & $95.72\pm0.78$ \\
        \hline
    \end{tabular}

    \vspace{1mm}
    \begin{minipage}{\columnwidth}
        \scriptsize
        \textit{Note:} Corrupted DSM denotes descriptions with intentionally introduced attribute errors. Percentages indicate the proportion of perturbed test samples. Shuffled DSM denotes randomly mismatched semantic descriptions and visual--tactile pairs.
    \end{minipage}
\end{table}

As shown in Table~\ref{tab:semantic_robustness}, removing category-related and functional cues reduces language-only accuracy from 85.42\% to 79.36\% and 76.85\%, respectively. Nevertheless, Category-Removed DSM and Attribute-Only DSM achieve 97.21\% and 97.08\% in the trimodal setting, outperforming VT-GraphNet (96.60\%). The prompt sensitivity results show relatively stable performance across prompt formulations (97.12\%--97.67\%), with the structured prompt achieving the highest accuracy. Furthermore, accuracy decreases progressively with increasing semantic corruption, from 97.67\% to 96.58\% under 30\% corruption, while shuffled descriptions reduce accuracy to 95.72\%. These results indicate that DSM provides complementary semantic information beyond explicit category cues, while its effectiveness depends on semantic quality and relevance.

\subsubsection{Cross-instance Object Classification}
\label{subsubsec:cross_instance}

To further evaluate the generalization capability of VTL-GraphNet toward unseen physical objects, we conducted an additional cross-instance object classification experiment on the CoRe-VTL dataset. Unlike conventional paired-sample-level evaluation, this experiment adopts an object-instance-disjoint data partitioning strategy. Specifically, a five-fold cross-validation protocol was implemented using physical object identifiers as grouping variables, ensuring that all observations from the same object instance were assigned to the same fold. Consequently, the model is evaluated on physical object instances that are not encountered during training, while maintaining the same object category space. This setting provides a more rigorous assessment of instance-level generalization.

\begin{table}[!t]
    \centering
    \caption{Cross-instance Classification Performance on CoRe-VTL (Mean $\pm$ Std)}
    \label{tab:cross_instance}
    \scriptsize
    \setlength{\tabcolsep}{2pt}
    \renewcommand{\arraystretch}{1.2}
    \resizebox{\columnwidth}{!}{
    \begin{tabular}{lcccc}
        \hline
        \textbf{Model} &
        \textbf{Accuracy} &
        \textbf{Precision} &
        \textbf{Recall} &
        \textbf{F1-score} \\
        \hline

        V-GraphNet
        & $88.42\pm1.35$
        & $88.65\pm1.28$
        & $88.31\pm1.42$
        & $88.38\pm1.37$ \\

        T-GraphNet
        & $90.16\pm1.18$
        & $90.32\pm1.12$
        & $90.08\pm1.23$
        & $90.12\pm1.19$ \\

        VT-GraphNet
        & $91.62\pm0.96$
        & $91.78\pm0.91$
        & $91.51\pm1.02$
        & $91.59\pm0.98$ \\

        VTL-GraphNet
        & $\mathbf{94.18\pm0.82}$
        & $\mathbf{94.25\pm0.78}$
        & $\mathbf{94.06\pm0.87}$
        & $\mathbf{94.12\pm0.84}$ \\

        \hline
    \end{tabular}
    }
\end{table}

As shown in Table~\ref{tab:cross_instance}, all models exhibit reduced classification performance under cross-instance evaluation compared with conventional paired-sample-level evaluation. Nevertheless, VTL-GraphNet achieves the highest accuracy of 94.18\%, outperforming VT-GraphNet by 2.56 percentage points. Notably, the performance gain introduced by DSM increases from 1.07 percentage points under sample-level evaluation to 2.56 percentage points under cross-instance evaluation. This observation suggests that high-level semantic representations may help mitigate instance-specific variations in visual and tactile observations, thereby enhancing generalization toward unseen physical objects.

\subsection{Visualization and Analysis of Multimodal Representations}
\label{subsec:visualization}

\begin{figure}[!t]
    \centering
    \includegraphics[width=\columnwidth]{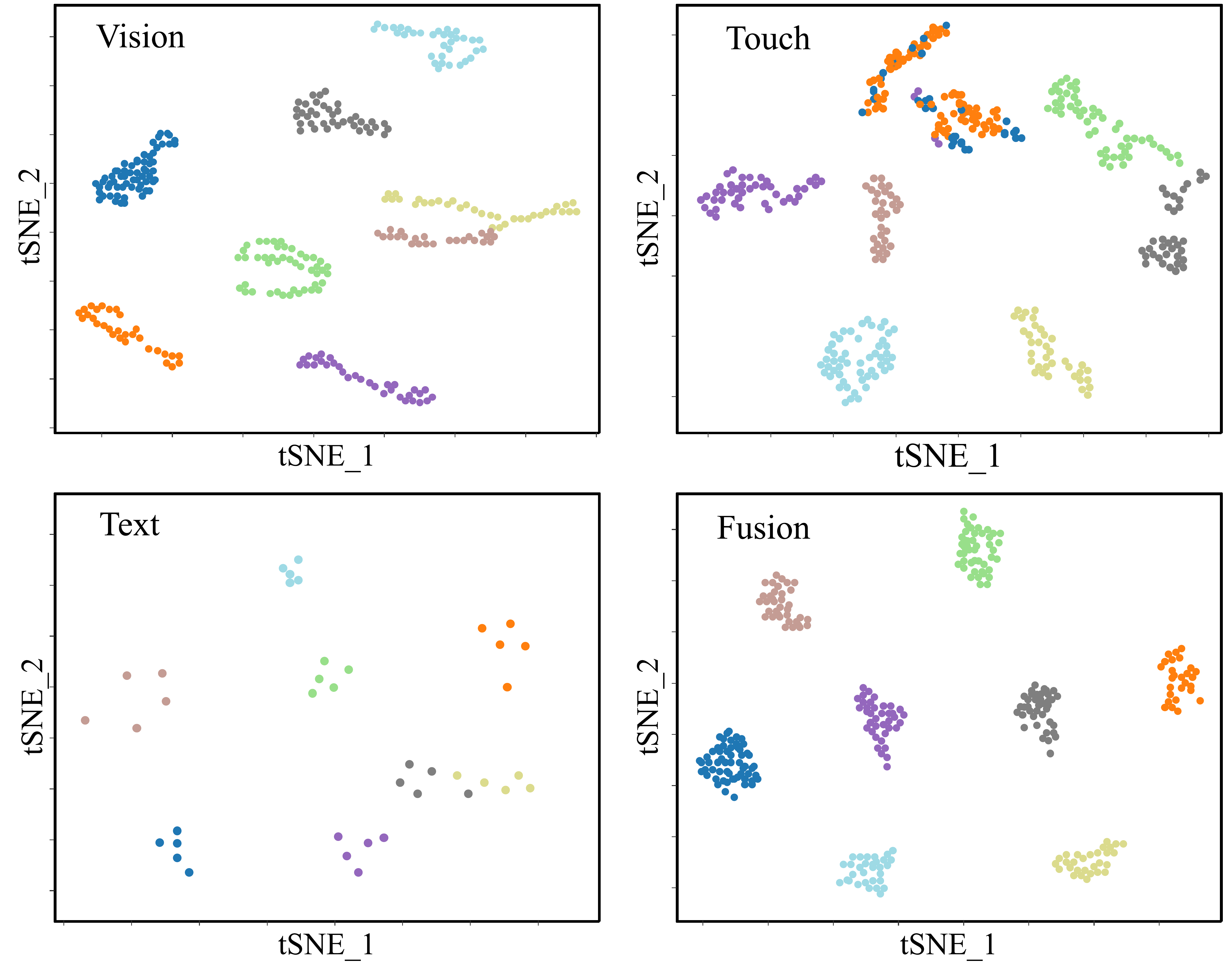}
    \caption{t-SNE visualization of visual, tactile, semantic, and fused representations on the CoRe-VTL dataset.}
    \label{fig:tsne}
\end{figure}

\begin{figure}[!t]
    \centering
    \includegraphics[width=\columnwidth]{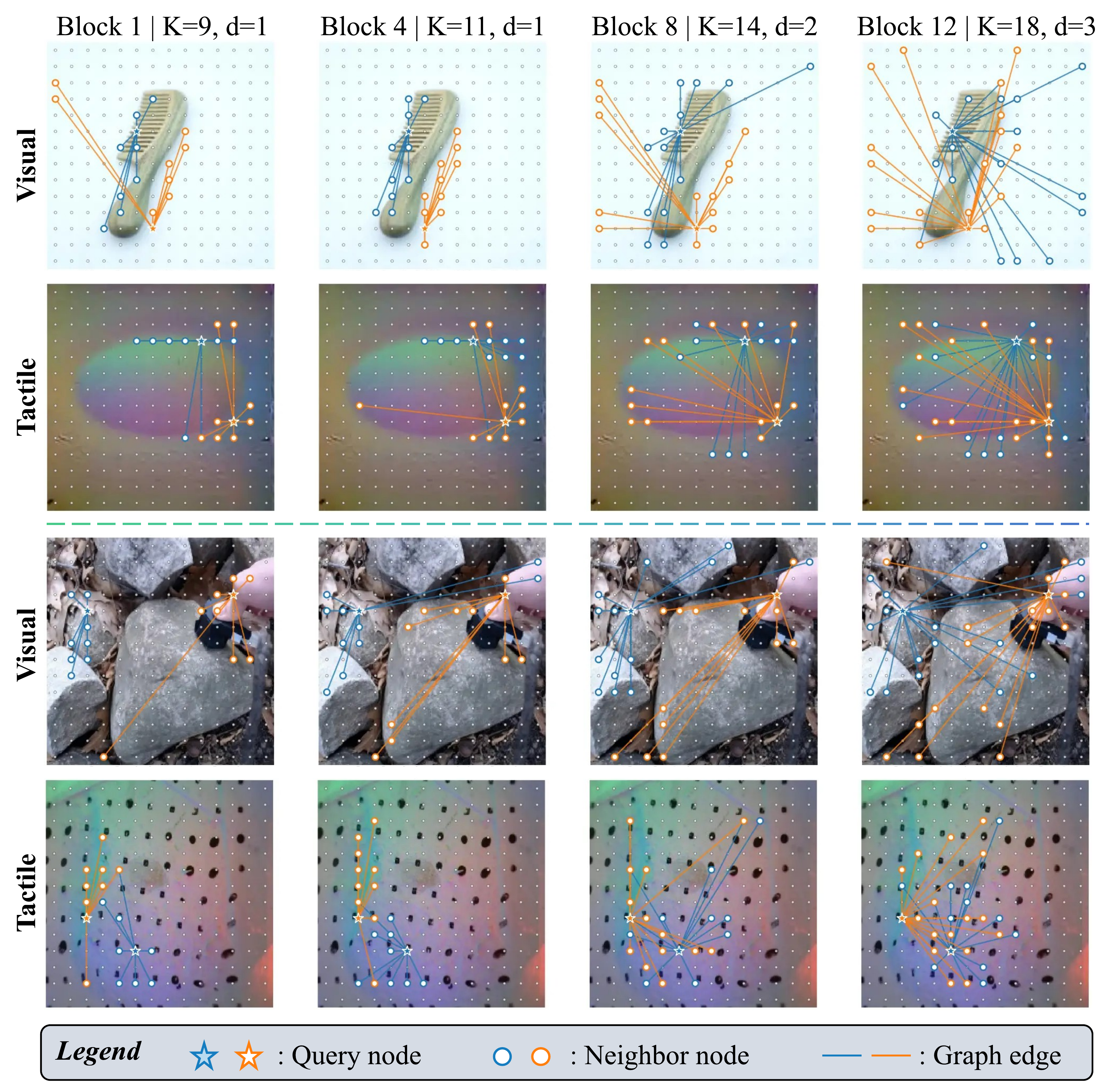}
    \caption{Visualization of P2G graph structures at different network blocks for visual and tactile modalities.}
    \label{fig:graph_visualization}
    \vspace{-4mm}
\end{figure}

\subsubsection{Feature Visualization}
\label{subsubsec:feature_visualization}

To investigate the representation characteristics of different modalities, t-SNE was employed to visualize the visual, tactile, textual semantic, and fused features on the CoRe-VTL dataset, as shown in Fig.~\ref{fig:tsne}. The visual features exhibit partial inter-class overlap, which may be attributed to similarities in object appearance. Tactile features show relatively better class separation but retain intra-class variations caused by multi-location contact sampling. The semantic representations exhibit relatively consistent category-level structures while retaining limited intra-class compactness. This may be attributed to the high-level abstraction of DSM, which captures shared semantic attributes across different observations but provides less fine-grained sample-specific information than direct visual and tactile representations. In comparison, the fused representations exhibit more compact intra-class distributions and clearer inter-class separation, suggesting that the integration of complementary perceptual and derived semantic representations facilitates discriminative feature learning.

\subsubsection{Graph Visualization}
\label{subsubsec:graph_visualization}

To illustrate the graph construction process, Fig.~\ref{fig:graph_visualization} presents the visual and tactile graph structures at Blocks 1, 4, 8, and 12 of the P2G backbone. As the network progresses, the neighborhood size increases from 9 to 18, accompanied by an increase in the dilation rate from 1 to 3. These configurations progressively expand the feature-space neighborhoods, enabling graph convolution layers to aggregate contextual information from a broader set of feature-related nodes. Moreover, visual and tactile graphs exhibit different neighborhood configurations due to their distinct feature distributions. Although the graph nodes retain their original patch positions for visualization, neighborhood connections are determined by feature-space KNN rather than explicit spatial proximity. Consequently, the selected neighbors reflect learned feature relationships within each modality, rather than guaranteed spatial adjacency or physical correspondence. These results illustrate the progressive and modality-specific neighborhood construction capability of P2G.

\section{Conclusion}
\label{sec:conclusion}

This paper proposes VTL-GraphNet, a VTL fusion framework for object recognition. The framework employs modality-specific dynamic graph learning to capture relational dependencies and relative feature variations, incorporates DSM to provide high-level semantic information, and integrates perceptual and semantic representations through the LMO. Experimental results on public and self-collected datasets demonstrate the effectiveness of VTL-GraphNet, while ablation studies further validate the contributions of its key components. Despite these results, the framework lacks explicit cross-modal physical correspondence modeling and relies on offline semantic generation. Future work will focus on efficient graph learning, cross-modal geometric modeling, and end-to-end semantic learning for complex robotic manipulation tasks.

\nocite{*}
\bibliographystyle{IEEEtran}
\bibliography{references}

\end{document}